\documentclass[conference]{IEEEtran}
\IEEEoverridecommandlockouts

\usepackage{cite}
\usepackage{amsmath,amssymb,amsfonts}
\usepackage{algorithmic}
\usepackage{graphicx}
\usepackage{textcomp}
\usepackage{xcolor}

\newcommand{\R}{\mathbb{R}}

\def\BibTeX{{\rm B\kern-.05em{\sc i\kern-.025em b}\kern-.08em
    T\kern-.1667em\lower.7ex\hbox{E}\kern-.125emX}}
\begin{document}

\title{Binarization in low-rank approximation and non-negative matrix factorization

\thanks{D.N. and A.S. were supported by NSF DMS \#2408912. Y.P. was supported by NSERC.}
}

\author{\IEEEauthorblockN{Alexander Sietsema}
\IEEEauthorblockA{\textit{Department of Mathematics} \\
\textit{University of California, Los Angeles}\\
Los Angeles, CA, USA\\
alexsietsema@math.ucla.edu}
\and
\IEEEauthorblockN{Deanna Needell}
\IEEEauthorblockA{\textit{Department of Mathematics} \\
\textit{University of California, Los Angeles}\\
Los Angeles, CA, USA\\
deanna@math.ucla.edu}
\and
\IEEEauthorblockN{Yaniv Plan}
\IEEEauthorblockA{\textit{Department of Mathematics} \\
\textit{University of British Columbia}\\
Vancouver, BC, Canada \\
yaniv@math.ubc.ca}
}

\maketitle

\begin{abstract}
Non-negative matrix factorization (NMF) is a ubiquitous tool for analyzing high-dimensional data. In many data science applications, practitioners prefer to quantize input data in order to improve memory efficiency, remove noise, or understand simpler properties of the data. The effects of this decision are relatively underexplored in the context of NMF. Past work on near-low-rank matrix completion has surprisingly indicated that binarizing (2-quantizing) continuous input data can provide improved inference on binary tasks compared to using the original, non-binarized data as input. In this paper, we explore the effects of binarization on NMF for reconstruction and matrix completion tasks. We provide a new geometric interpretation of the behavior of low-rank matrix approximation for binarization. In synthetic and real-data experiments, we demonstrate situations in which quantization dramatically improves inference for NMF, as well as situations in which it harms inference. Our goal is to provide practical guidance on when to quantize for real-world applications. 
\end{abstract}



\section{Introduction}
\label{sec:introduction}

Low-rank factorization techniques for high-dimensional, nonnegative data have become increasingly important in recent years, with applications in attention mechanisms, image processing, natural language processing, and recommender systems \cite{lowrankapproximation, gillisbook ,nmfsurvey, attention}. For many data science applications, non-negative matrix factorization (NMF) is a popular method which decomposes a non-negative data matrix into two non-negative factor matrices. As the components are non-negative, these factorizations form parts-based representations of the data \cite{leeseung}.

At the same time, quantization (or ``binning'') is a popular preprocessing step, used for compression or improving inference \cite{binning, quantization, quantizationdatascience}. Recent work in near-low-rank matrix completion \cite{1bmc} surprisingly demonstrated that binarizing (2-quantizing) continuous input data can provide better results at binary prediction tasks (that is, predicting whether a given entry is above or below average) than simply using the original, full-information input data.  

In this work, we explore the ways in which binarization affects inference in low-rank factorizations of nonnegative data. Specifically, we ask: 
\begin{itemize}
    \item Given continuous input data, what is the \textit{binary accuracy} of the resulting factorization, that is, what is the average number of entries which are on the same side of some threshold compared to the original data? 
    \item When does binarizing input data improve binary accuracy?
\end{itemize}

We explore some of the theory behind binarization and verify our observations with experiments on synthetic and real data. While we mainly consider NMF, this perspective can apply more broadly to general low-rank approximation problems.
\section{Theory}
\label{sec:theory}

Given a non-negative matrix $A \in \R_+^{m \times n}$, NMF constructs a factorization into components $W \in \R_+^{m\times r}, H \in \R_+^{r \times n}, r \ll m,n$ such that $\|A - WH\|_F^2$ is minimized. The binary accuracy of the resulting factorization is then
\begin{multline}
\mathrm{Acc}(A,W,H) =\\
\frac{1}{mn}\sum_{i \leq m, j \leq n} \mathrm{XNOR}(\mathbf{1}_{[A_{i,j} > t_j]}, \mathbf{1}_{[(WH)_{i,j} > t_j]}),
\label{eq:binaryaccuracy}
\end{multline}
where $t_j$ denotes the threshold for the $j$th column and $\mathbf{1}$ denotes the indicator function, and $\mathrm{XNOR}$ returns $1$ with matching inputs and $0$ otherwise. We consider binarizing by column, as different features may have different distributions.

\subsection{Challenges of non-negativity}

Before discussing heuristic results, we briefly describe the challenges involved in analyzing the non-negative problem, compared to past techniques. In \cite{1bmc}, rather than hard thresholding, the authors consider reconstructing an underlying data matrix $X$ from an observed binary matrix $Y$ by maximizing a log-likelihood objective

\begin{multline}\mathcal{L}_{\Omega, Y}(X) = \sum_{(i,j) \in \Omega} [\mathbf{1}_{[Y_{i,j} = 1]} \log (f(X_{i,j}))\\+ \mathbf{1}_{[Y_{i,j} = -1]} \log (1-f(X_{i,j}))],
\label{eq:loglikelihood}
\end{multline}

where $\Omega$ represents the indicator matrix of observed entries and $f(\cdot)$ represents an activation function which represents the probability that a given entry takes the positive value $+1$. In \cite{1bmc}, they suggest logistic or probit activations as activation functions, and provide recovery bounds for general activation functions satisfying certain properties. In the unconstrained case, by assuming bounded entries, it follows that matrices with similar entries have similar likelihoods.

This log-likelihood probabalistic analysis has severe limitations in the setting of non-negative completion or factorization, where the underlying data matrix $X$ should be non-negative. We assume a monotonic activation function $\hat{f}$ supported on $[0,\infty)$ such that $f(0)=0$ and $\lim_{x \to \infty} f(x)=1$, in other words, larger entries are more likely to take a positive binary value. In this case, we see that the term $\log(f(X_{i,j}))$ can grow in magnitude arbitrarily by sending $X_{i,j} \to 0$, so arbitrarily close matrices can have likelihoods that are arbitratrily close in magnitude. This breaks the proof strategy of \cite{1bmc}, and introduces challenges in the optimization process; many approaches using probabilistic activation functions encounter this problem. Other strategies, such as enforcing a lower bound on $X_{i,j}$ or choosing $f(0) > 0$ (as in work such as \cite{bnmf} using a shifted mean-sigmoid function), recover directly recover an unconstrained problem as in \cite{1bmc} up to translation or scaling.

\subsection{Heuristic results}

In this work, we instead consider a geometric interpretation of the problem, focusing on hard thresholding as in \eqref{eq:binaryaccuracy}. We interpret the rows of $A$ as data points in $\R^n$, the rows of $H$ as an $r$-dimensional basis in $\R^n$, and the rows of $W$ as the coefficients of the data points in that basis. As NMF minimizes $\|A-WH\|_F^2$, this acts similarly to a non-negative approximation of the projection onto the learned basis. To investigate the behavior of binary accuracy, we consider a simplifying case by fixing a basis $H$ and ask how arbitrary points are misclassified by projecting onto this basis.

\begin{figure}
    \centering
    \includegraphics[width=0.48\linewidth]{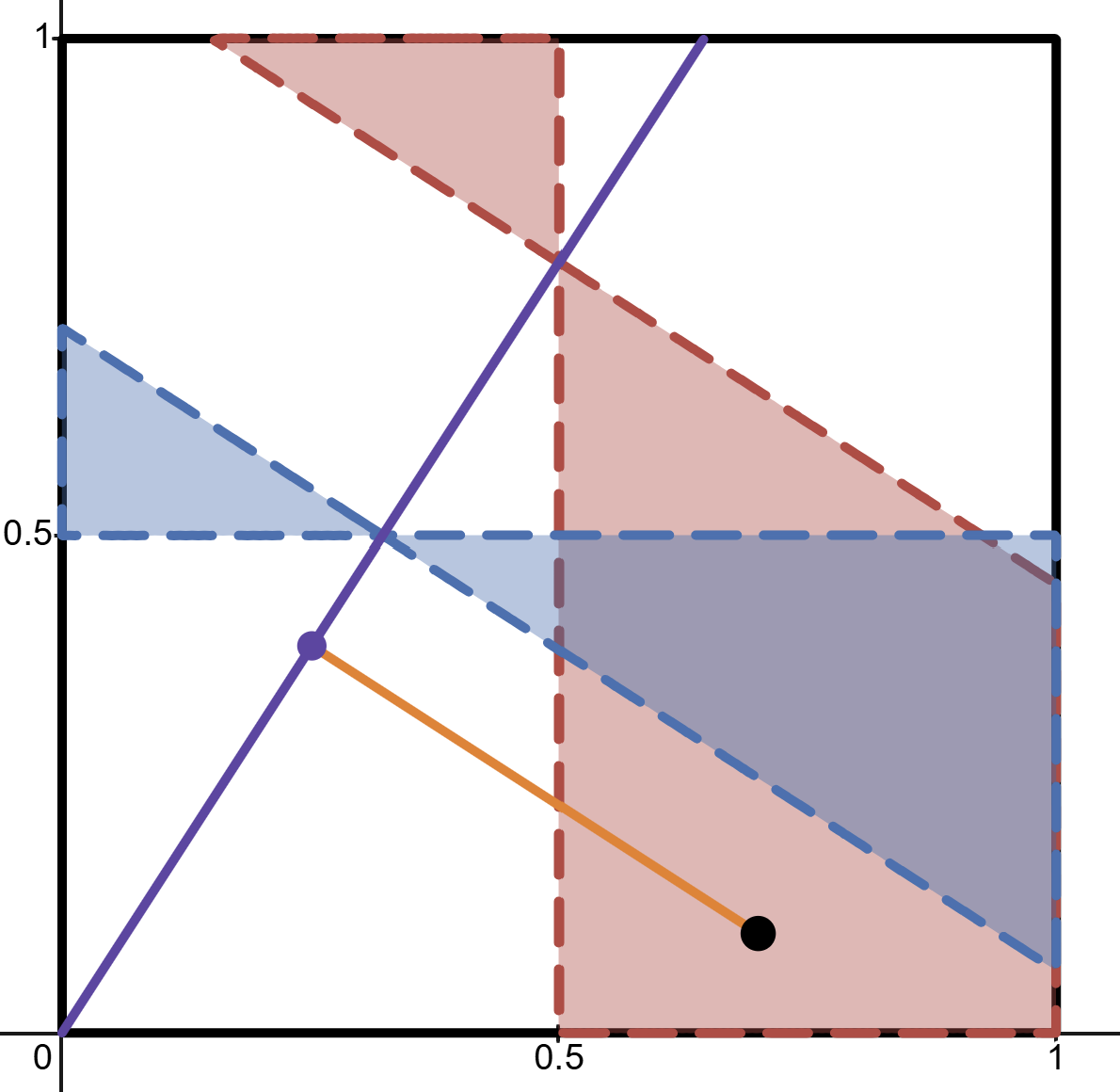}
    \hfill
    \includegraphics[width=0.48\linewidth]{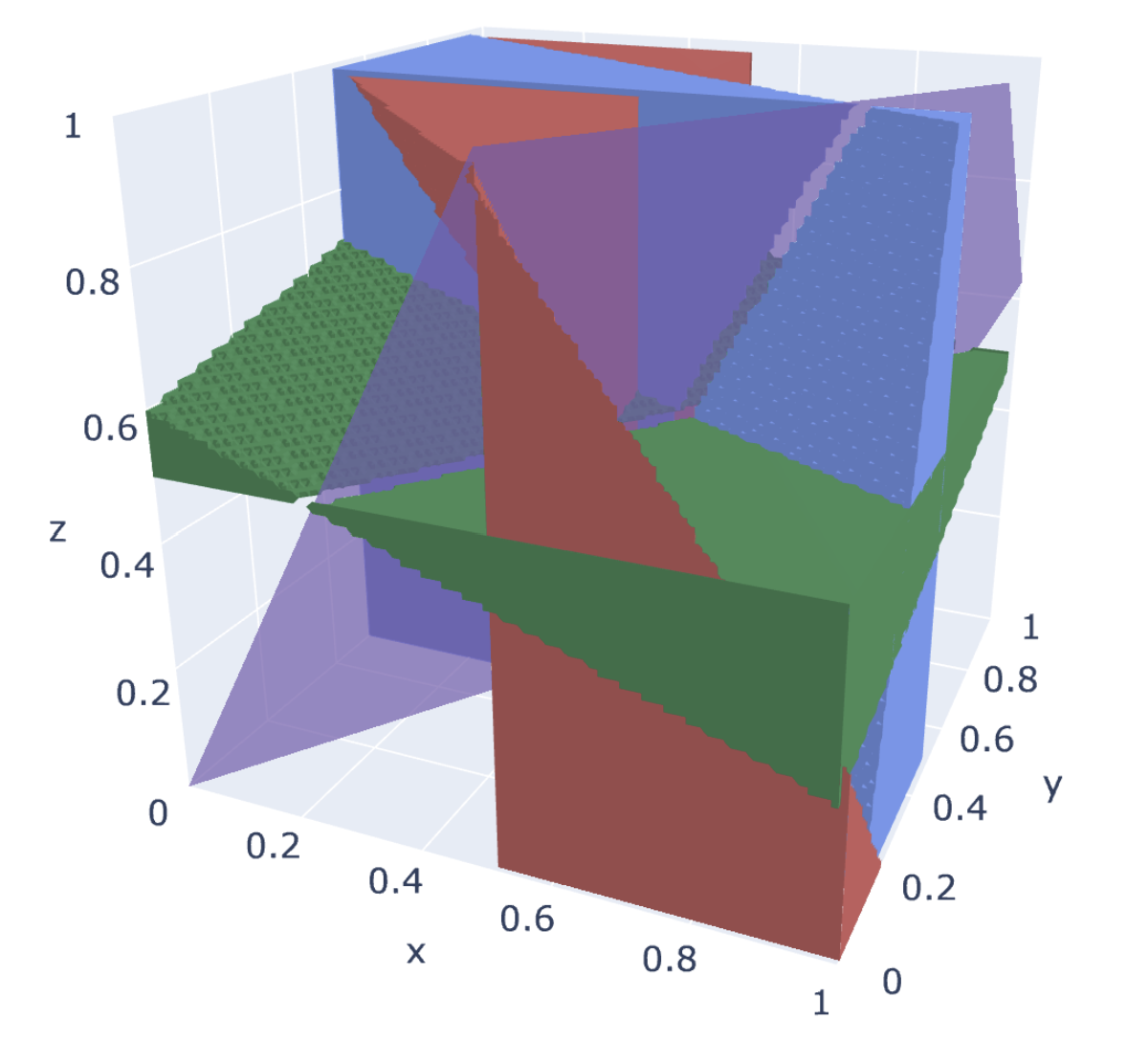}
    \caption{Misclassification regions in two (left) and three (right, approximate) dimensions. The shaded regions correspond to regions where the $x$ (red), $y$ (blue) and $z$ (green) entries of a given vector are misclassified after projection onto the learned basis (purple). In both cases, misclassification regions are the intersection of the 0.5 threshold with planes orthogonal to the learned basis.}
    \label{fig:regions}
\end{figure}

In Figure~\ref{fig:regions}, we show examples with $n=2, r=1$ and $n=3, r=2$, with thresholds $t_x = t_y = t_z = 0.5$. The shaded regions in each diagram correspond to the regions in which each entry is misclassified. For example, with $n=2$, the point $(0.7, 0.1)$ misclassifies only the first entry, as the original first entry is greater than the 0.5 threshold, while the projection's first entry is less than the threshold. We see that, as in \eqref{eq:binaryaccuracy}, these misclassification regions are defined by an axis-aligned boundary and an boundary orthogonal to the basis plane. As long as the basis plane is itself not axis-aligned, the volume of the misclassification regions must be small for points very close to the basis. Furthermore, this indicates that points near the boundary of the unit cube have the the best chance of being misclassified, as the volume of the regions is largest away from the basis.

In this model, the binarization process corresponds to mapping each data point onto its thresholded version, corresponding to some vertex of the hypercube $\{0,1\}^n$. These vertices are often contained in the same number or fewer of the misclassification regions than their preimages: for example, in the left two-dimensional example in Figure~\ref{fig:regions}, even though the vertex $(1,0)$ is misclassified in the $x$ coordinate, the set of points which threshold to it (the bottom-right quadrant) are all misclassified in at least one coordinate as well. This intuition largely persists to the higher-dimensional case as well. This indicates that binarization may generally not hurt.

We draw two conclusions from this analysis: first, datasets with points highly concentrated around a particular low-rank basis are likely to have high binary accuracies. Conversely, we should expect NMF to perform poorly on sparse, continuous data, especially data which is tightly clustered in the input space.

\section{Experiments}
\label{sec:experiments}

To validate these observations, we compare the performance of NMF with and without binarization across four datasets: 
\begin{enumerate}
    \item A synthetic, low-rank dataset with randomly sampled factors $W \in \R_+^{1000\times 10}, H \in \R_+^{10 \times 25} \sim \mathrm{Unif}(0,1)$.
    \item A synthetic, sparse clustered dataset of 100 repeated observations of 10 random centers $\{v_i\}_{i=1}^{10} \in \R_+^{25}$ with 0.4 random sparsity rate.
    \item A breast cancer identification dataset consisting of 30 features, constructed from 569 images of benign and malignant breast masses, provided by the UCI Machine Learning repository \cite{breast_cancer}.
    \item A glass identification dataset consisting of physical measurements of 214 glass samples of 10 different types, provided by the UCI Machine Learning Repository \cite{glass}.
\end{enumerate} 

Multiplicative noise sampled in $\mathrm{Unif}(0.9, 1.0)$ is added to the synthetic datasets, and the real datasets are preprocessed by linearly scaling the columns into $[0,1]$. This ensures that each dataset lies in the unit cube as in Section~\ref{sec:theory}. For each dataset, we compare the binary accuracy of the reconstruction compared to the original data matrix. We binarize the datasets by determining whether each entry is larger or smaller than the median of its column. We run both methods for 5000 iterations across a range of rank settings, and plot the mean binary accuracy over 10 trials.

\begin{figure}
    \centering
    \includegraphics[width=0.48\linewidth]{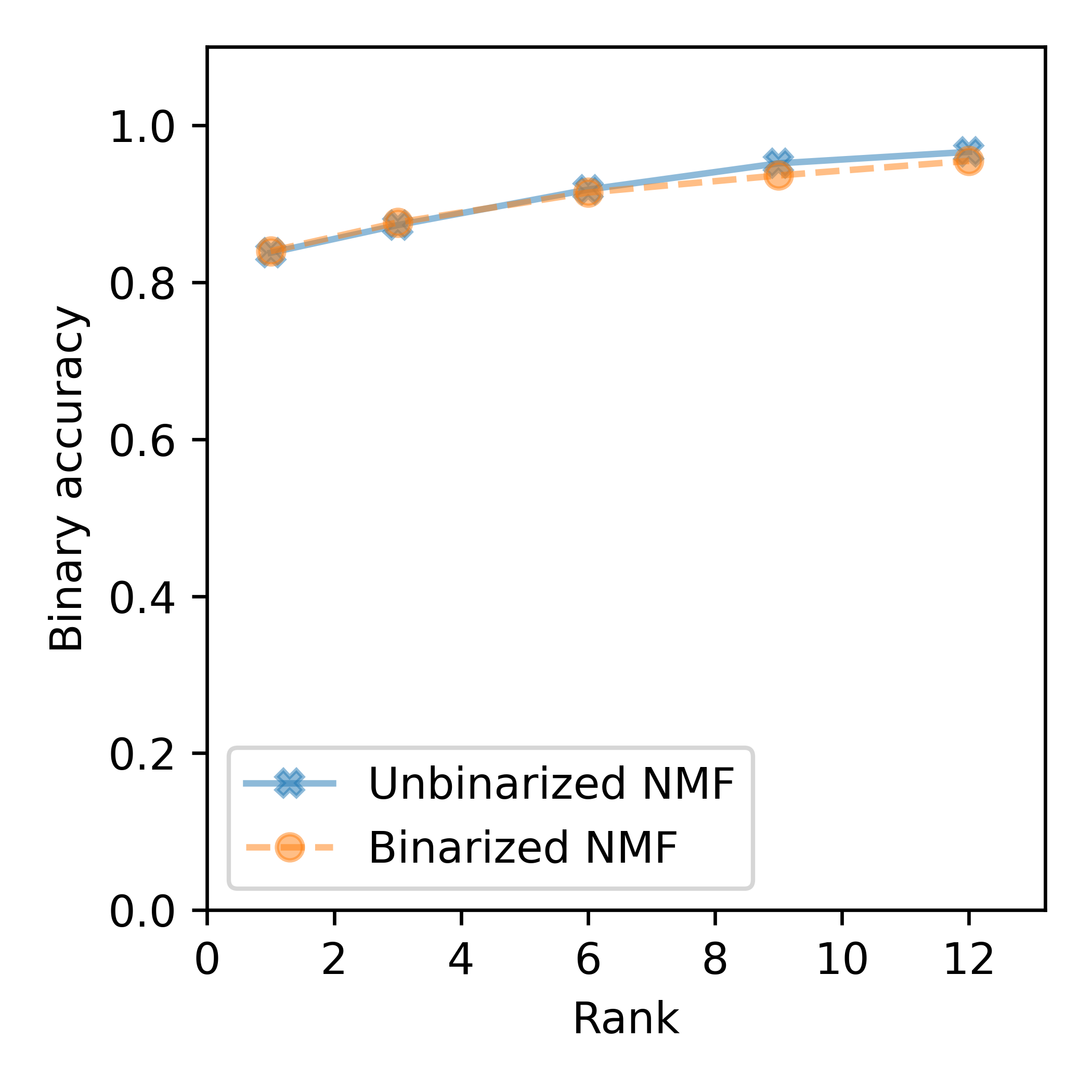}
    \hfill
    \includegraphics[width=0.48\linewidth]{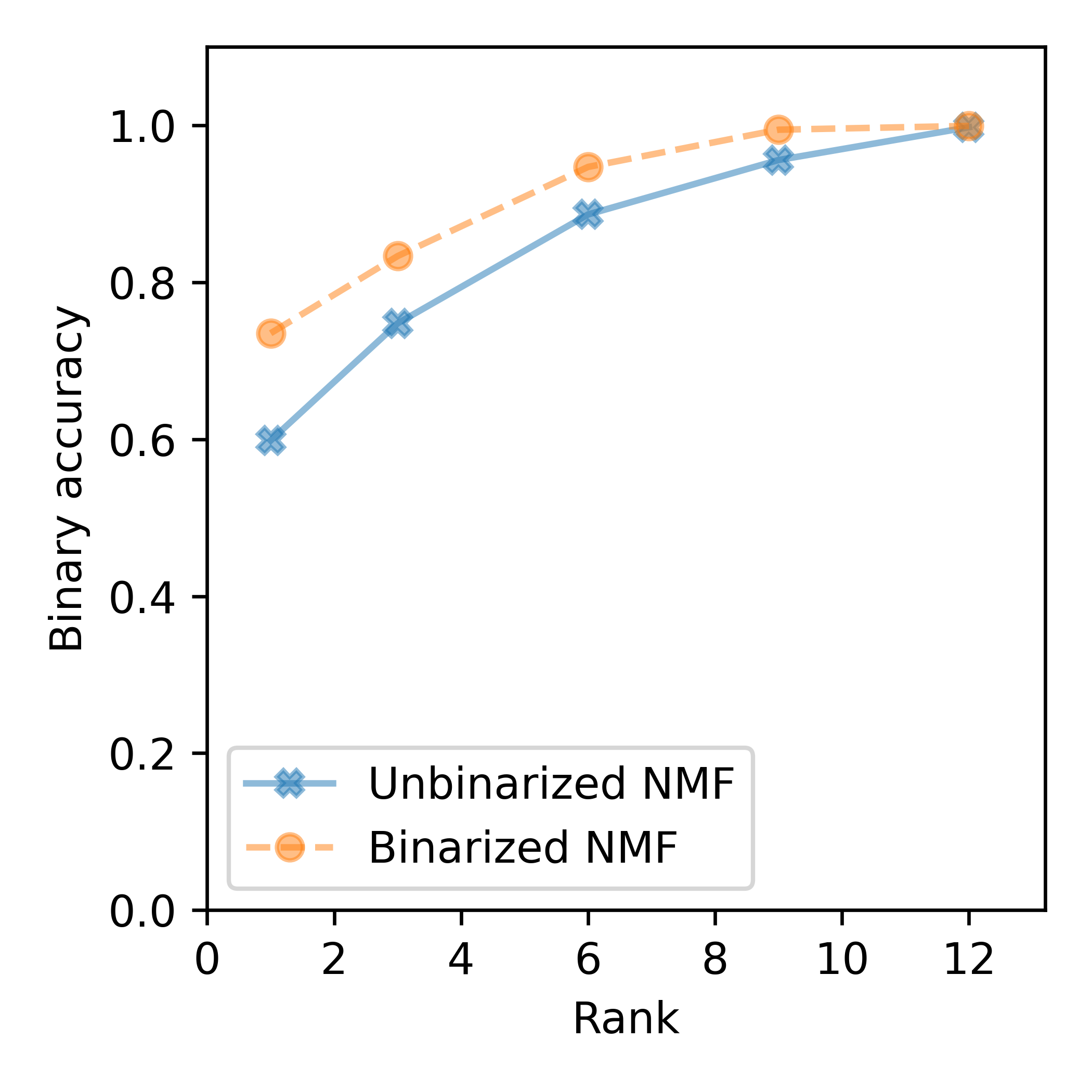}
    \caption{Binary reconstruction accuracies for NMF with and without binarization applied to the synthetic low-rank dataset (left) and the synthetic sparse cluster dataset (right).}
    \label{fig:synthetic}
\end{figure}

\begin{figure}
    \centering
    \includegraphics[width=0.48\linewidth]{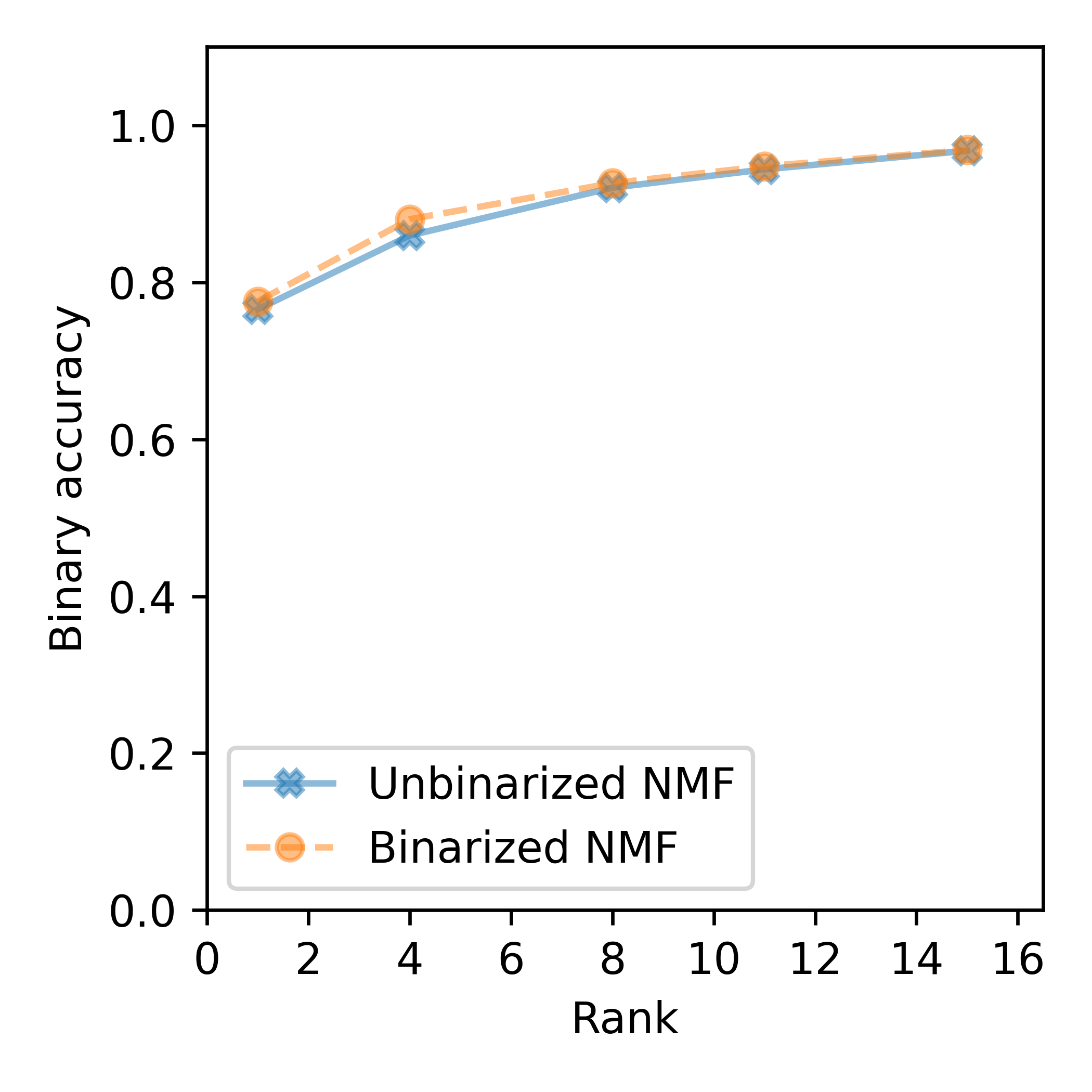}
    \hfill
    \includegraphics[width=0.48\linewidth]{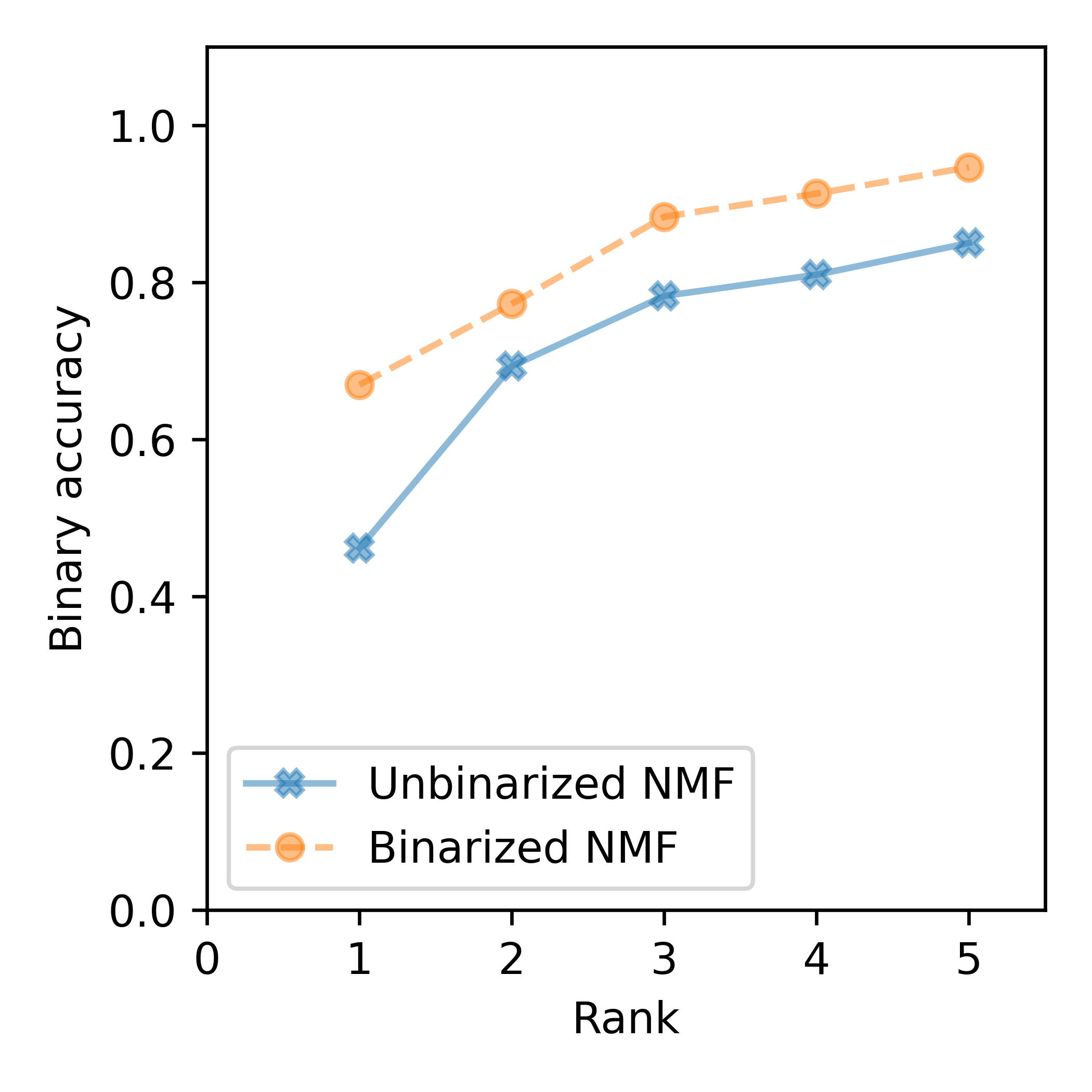}
    \caption{Binary reconstruction accuracies for NMF with and without binarization applied to the breast cancer dataset (left) and the glass dataset (right).}
    \label{fig:real}
\end{figure}

\paragraph{Matrix factorization} We first consider factorization tasks without missing data. In Figure~\ref{fig:synthetic}, we compare the performance of NMF with and without binarization on the two synthetic datasets. We see that there is a significant difference in performance: unbinarized NMF has very high binary accuracies on the low-rank data, even at rank one, but on the sparse cluster data it has poor accuracies $(\sim 60\%)$ at low ranks. On the other hand, binarized NMF has a significantly higher accuracy than unbinarized NMF at low ranks, and is no worse across all rank settings. This indicates that data distribution plays a significant role in the effects of quantization on binary accuracies.

These observations are not limited only to synthetic data. In Figure~\ref{fig:real}, we observe even more dramatic differences: On the breast cancer dataset, the two methods perform nearly identically. On the glass dataset, however, binarized NMF performs around 10\% better than unbinarized NMF across all rank settings, similar to the differences observed in \cite{1bmc}. Indeed, the glass dataset is significantly sparser than the breast cancer dataset.

\paragraph{Matrix completion} We repeat the same experiments in the setting of \textit{matrix completion}, where for each trial, entries are uniformly separated into a train and test set with an 80\%/20\% split. We take the marginalization approach to handling missing data as in \cite{nielsen, morup}, in which the missing entries are masked from the objective as $\|A - R \odot WH\|_F^2$, where $R$ is the entrywise indicator matrix on the train set and $\odot$ denotes entrywise multiplication. The resulting update computation therefore does not incorporate information from the test dataset into gradient computations.

\begin{figure}
    \centering
    \includegraphics[width=0.48\linewidth]{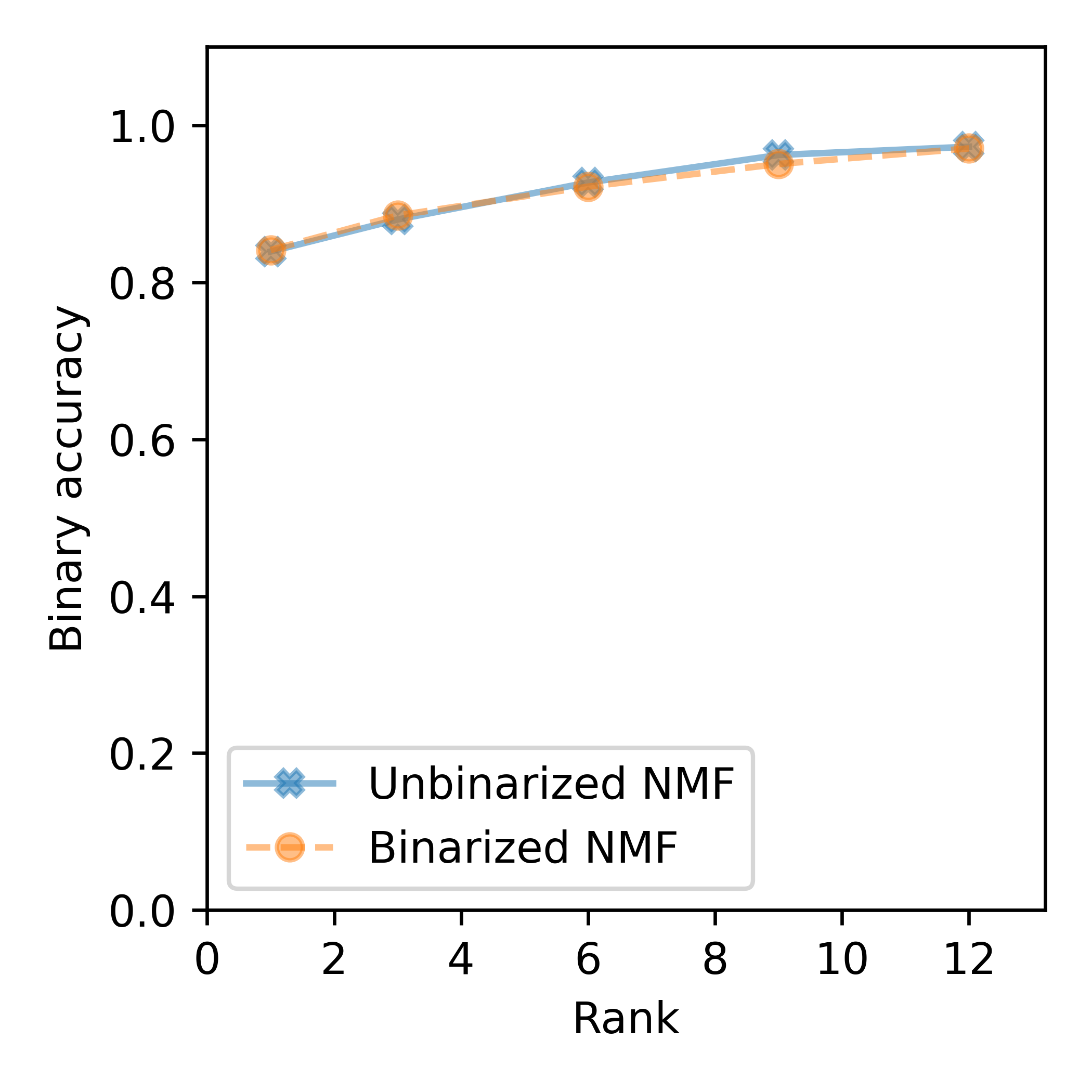}
    \hfill
    \includegraphics[width=0.48\linewidth]{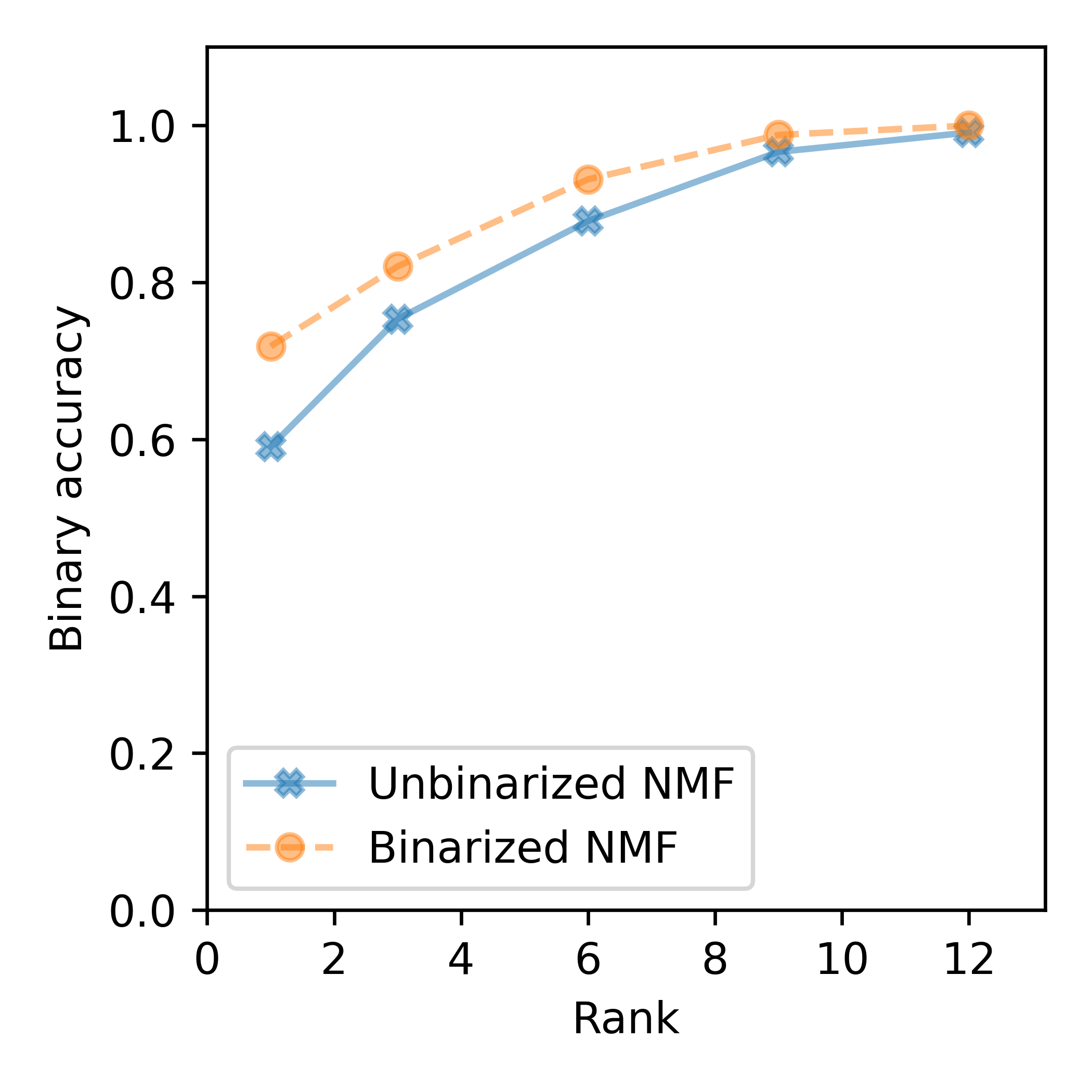}
    \caption{Binary reconstruction \textit{train} accuracies for NMF matrix completion with and without binarization applied to the synthetic low-rank dataset (left) and the synthetic sparse cluster dataset (right).}
    \label{fig:synthetic_completion_train}
\end{figure}

\begin{figure}
    \centering
    \includegraphics[width=0.48\linewidth]{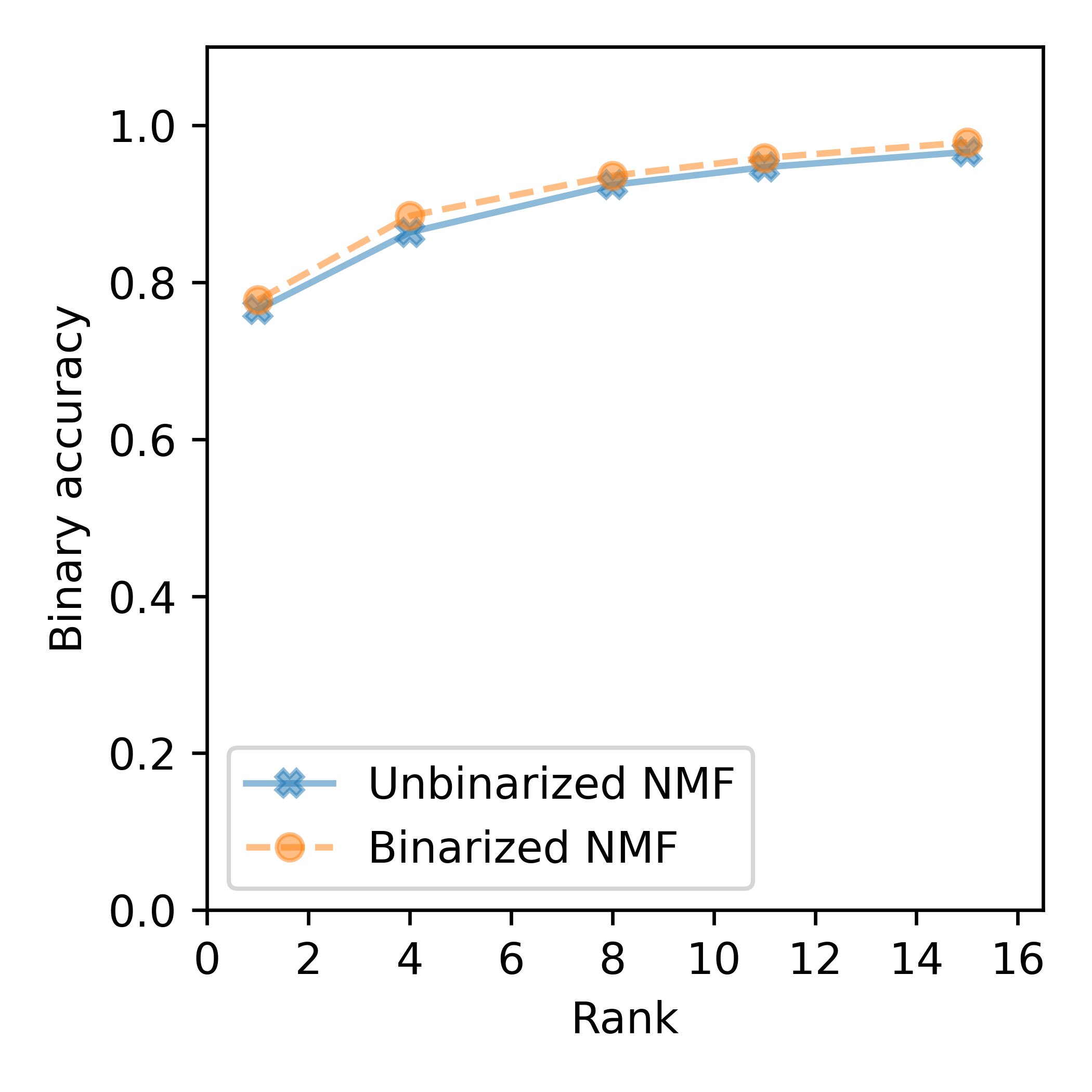}
    \hfill
    \includegraphics[width=0.48\linewidth]{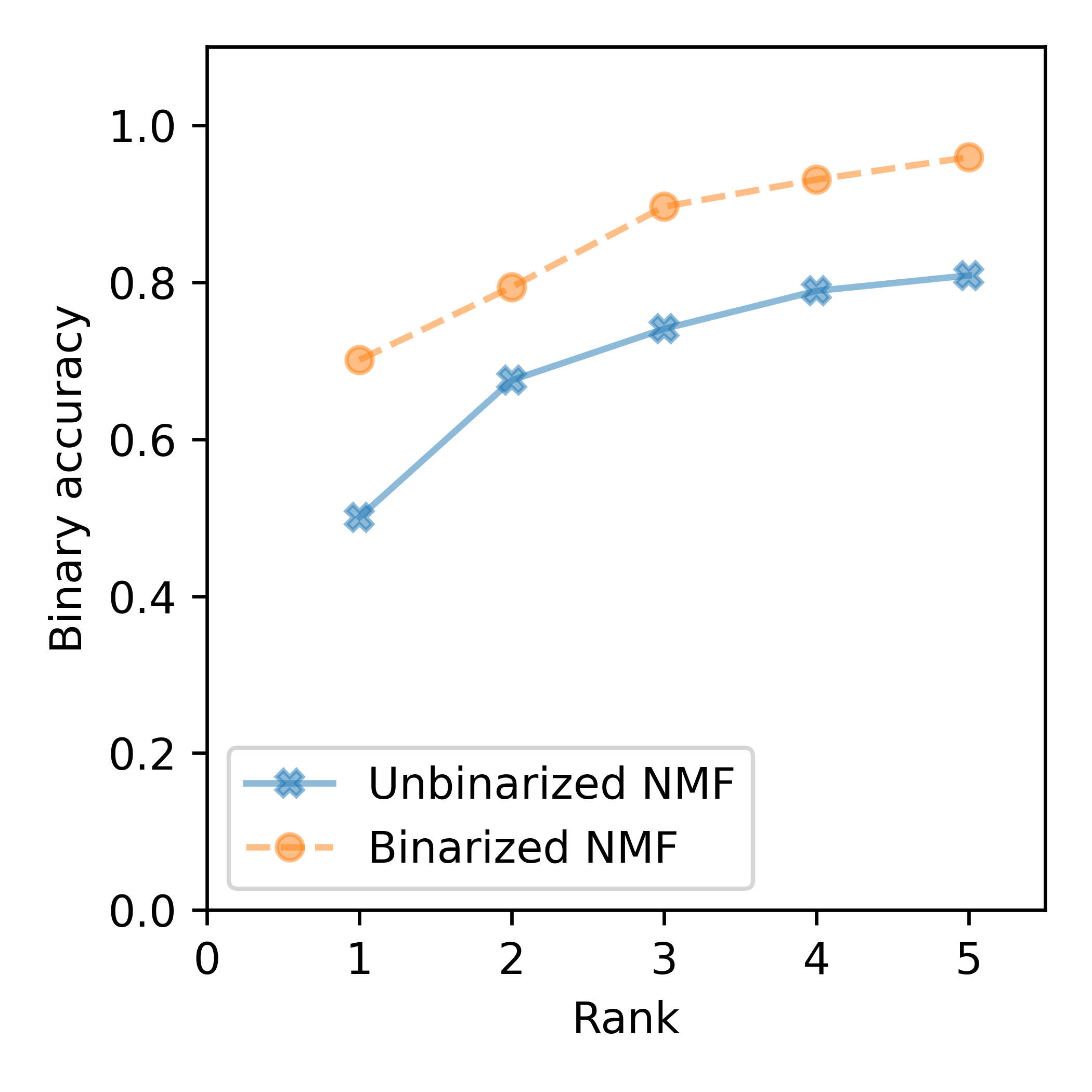}
    \caption{Binary reconstruction \textit{train} accuracies for NMF matrix completion with and without binarization applied to the breast cancer dataset (left) and the glass dataset (right).}
    \label{fig:real_completion_train}
\end{figure}

\begin{figure}
    \centering
    \includegraphics[width=0.48\linewidth]{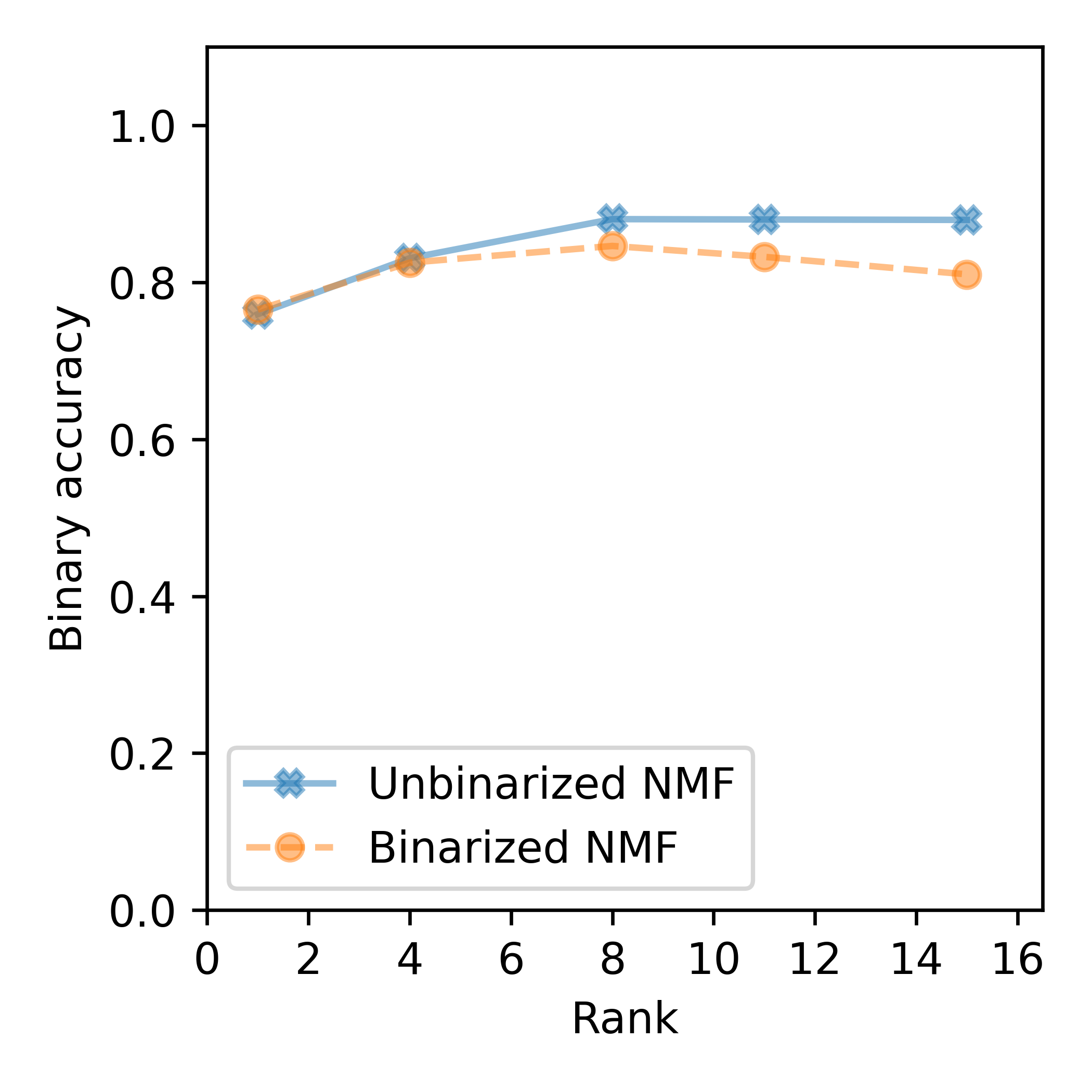}
    \hfill
    \includegraphics[width=0.48\linewidth]{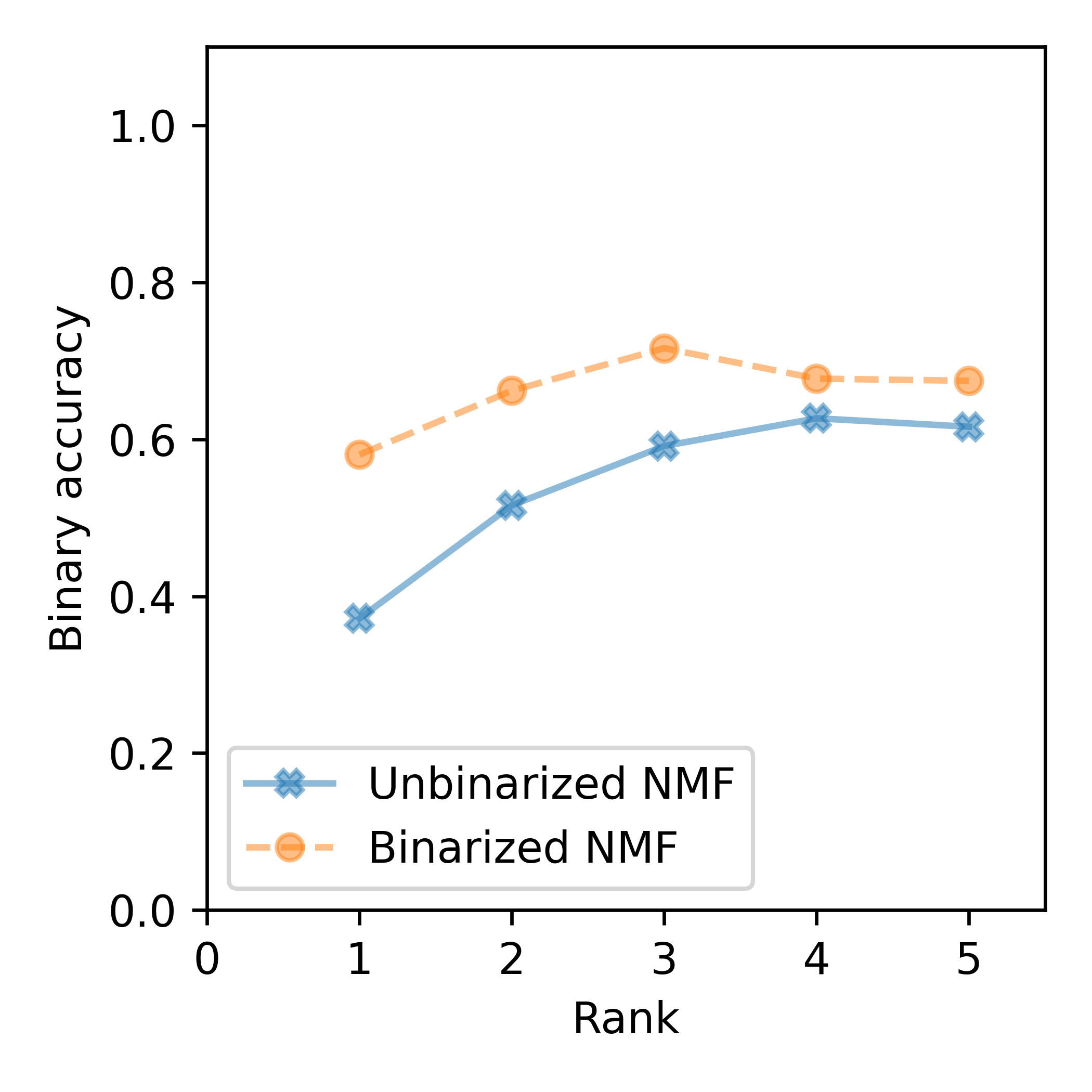}
    \caption{Binary reconstruction \textit{test} accuracies for NMF matrix completion with and without binarization applied to the breast cancer dataset (left) and the glass dataset (right).}
    \label{fig:real_completion_test}
\end{figure}

In Figure~\ref{fig:synthetic_completion_train} and Figure~\ref{fig:real_completion_train}, we plot the resulting train accuracies on the real and synthetic data, respectively, while Figures~\ref{fig:real_completion_train}~and~\ref{fig:real_completion_test} show the test accuracies. While the train accuracies are very similar to the full data reconstruction shown in Figures~\ref{fig:synthetic}~and~\ref{fig:real}, the test accuracies display qualitative differences. Unlike the full data reconstructions, we observe that for the low-rank and breast cancer data, unbinarized NMF has around $5-10\%$ higher accuracies than binarized NMF at large rank settings. Furthermore, binarized NMF \textit{loses} accuracy on both real datasets as the rank increases. 

\begin{figure}
    \centering
    \includegraphics[width=0.48\linewidth]{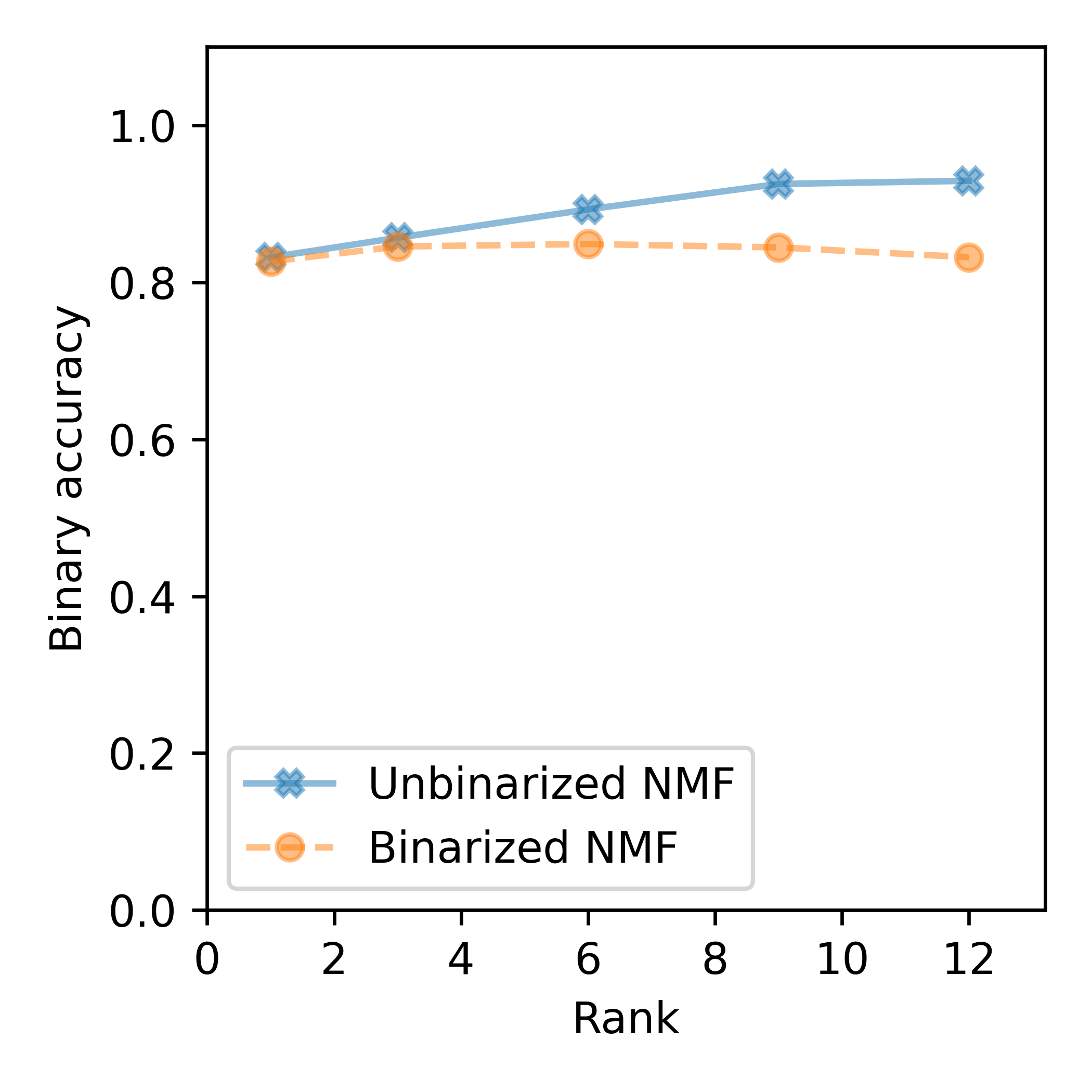}
    \hfill
    \includegraphics[width=0.48\linewidth]{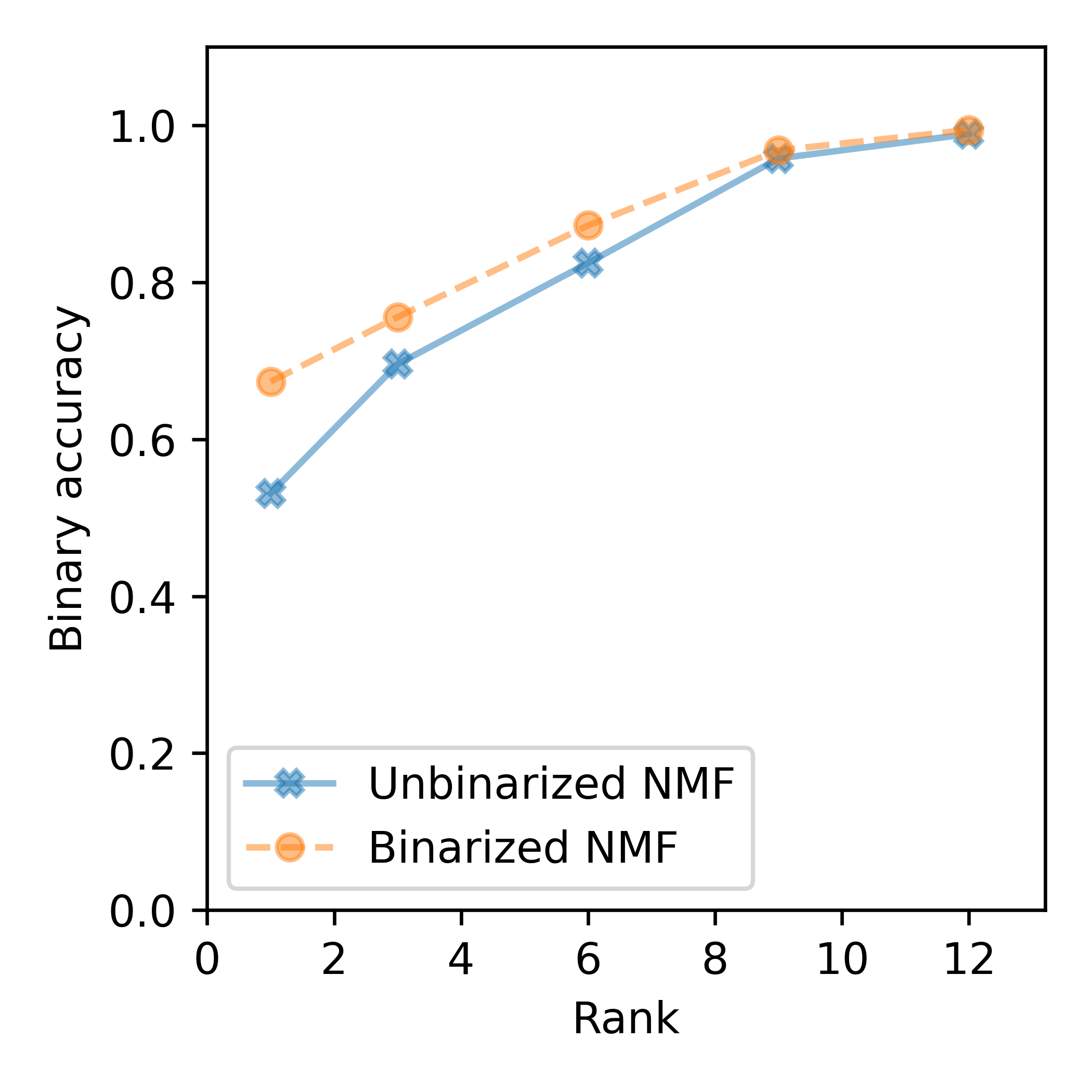}
    \caption{Binary reconstruction \textit{test} accuracies for NMF matrix completion with and without binarization applied to the synthetic low-rank dataset (left) and the synthetic sparse cluster dataset (right).}
    \label{fig:synthetic_completion_test}
\end{figure}

\section{Conclusion}

In this work, we discuss the effect of binarization as a pre-processing step for non-negative matrix factorization, and its effects on binary reconstruction accuracy of the resulting factorizations. Heuristically, we demonstrate that data geometry, especially sparse, clustered distributions, may contribute to binarization improving performance. In experiments, we validate these observations using synthetic and real data. We also show that for matrix completion tasks, binarization may hurt performance in some settings.

Overall, we conclude that the data distribution plays a significant role in the effects of quantization on binary accuracies, and care should be taken when deciding whether to binarize. In clustered, sparse settings, binarization may lead to dramatic improvements. These results motivate potential future directions on rigorously proving bounds for performance based on data geometry, as well as further empirical experiments for broader applications.



\begin{thebibliography}{00}
\bibitem{lowrankapproximation} Kishore Kumar, N., and Jan Schneider. ``Literature survey on low rank approximation of matrices,'' Linear and Multilinear Algebra 65, no. 11 (2017): 2212-2244.

\bibitem{gillisbook} Gillis, Nicolas. ``Nonnegative matrix factorization,'' Society for Industrial and Applied Mathematics, 2020.
\bibitem{nmfsurvey} Saberi-Movahed, Farid, Kamal Berahmand, Razieh Sheikhpour, Yuefeng Li, Shirui Pan, and Mahdi Jalili. ``Nonnegative matrix factorization in dimensionality reduction: A survey,'' ACM Computing Surveys 58, no. 5 (2025): 1-41.

\bibitem{attention} Wang, Sinong, Belinda Z. Li, Madian Khabsa, Han Fang, and Hao Ma. ``Linformer: Self-attention with linear complexity.'' arXiv preprint arXiv:2006.04768, unpublished (2020).


\bibitem{leeseung} Lee, Daniel D., and H. Sebastian Seung. ``Learning the parts of objects by non-negative matrix factorization,'' Nature 401, no. 6755 (1999): 788-791.

\bibitem{quantization} Gray, Robert M., and David L. Neuhoff. ``Quantization,'' IEEE transactions on information theory 44, no. 6 (2002): 2325-2383.

\bibitem{quantizationdatascience} Lybrand, Eric. ``Doing it for the bit: applications of quantization in data science and signal processing,'' Thesis, University of California, San Diego, 2021.

\bibitem{binning} Hair, Joseph F., William C. Black, Barry J. Babin, and Rolph E. Anderson. ``Multivariate data analysis.'' (2019).

\bibitem{1bmc} Davenport, Mark A., Yaniv Plan, Ewout Van Den Berg, and Mary Wootters. ``1-bit matrix completion,'' Information and Inference: A Journal of the IMA 3, no. 3 (2014): 189-223.

\bibitem{breast_cancer} Wolberg, William, Olvi Mangasarian, Nick Street, and W. Street. 1993. ``Breast cancer Wisconsin (diagnostic),'' UCI Machine Learning Repository. https://doi.org/10.24432/C5DW2B.
\bibitem{glass} German, B.. 1987. ``Glass identification,'' UCI Machine Learning Repository. https://doi.org/10.24432/C5WW2P.

\bibitem{glass} German, B.. 1987. ``Glass identification,'' UCI Machine Learning Repository. https://doi.org/10.24432/C5WW2P.

\bibitem{morup} Morup, Morten, Daniel M. Dunlavy, Evrim Acar, and Tamara Gibson Kolda. ``Scalable tensor factorizations with missing data''. No. SAND2010-2749C. Sandia National Laboratories, (2010).

\bibitem{nielsen} Nielsen, S{\o}ren F{\o}ns Vind, and Morten M{\o}rup. ``Non-negative tensor factorization with missing data for the modeling of gene expressions in the human brain.'' In 2014 IEEE International Workshop on Machine Learning for Signal Processing (MLSP), pp. 1-6. IEEE, (2014).

\bibitem{bnmf} Larsen, Jacob S{\o}gaard, and Line Katrine Harder Clemmensen. ``Non-negative matrix factorization for binary data.'' In 2015 7th International Joint Conference on Knowledge Discovery, Knowledge Engineering and Knowledge Management (IC3K), vol. 1, pp. 555-563. IEEE, (2015).
\end{thebibliography}
\end{document}